\documentclass[letterpaper,10pt]{article}

\usepackage{opticameet3} %% use version 3 for proper copyright statement

\newcommand\authormark[1]{\textsuperscript{#1}}

\usepackage{amsmath,amssymb}
\usepackage{booktabs}
\usepackage{graphicx}
\usepackage{tikz}
\usetikzlibrary{arrows.meta}
\usepackage[colorlinks=true,bookmarks=false,citecolor=blue,urlcolor=blue]{hyperref} %pdflatex
\usepackage{comment}
\usepackage[nolist]{acronym}
\usepackage{orcidlink}
\usepackage[caption=false,font=normalsize]{subfig}

\usepackage{etoolbox}
\apptocmd{\thebibliography}{\fontsize{8}{9}\selectfont}{}{}

\acrodef{AI}{artificial intelligence}
\acrodef{ASE}{amplified spontaneous emission}
\acrodef{BoL}{beginning of life}
\acrodef{GN}{Gaussian noise}
\acrodef{GSNR}{generalized signal-to-noise ratio}
\acrodef{MAE}{mean absolute error}
\acrodef{MLP}{multi-layer perceptron}
\acrodef{NLI}{nonlinear interference}
\acrodef{ONG}{Optical Networking Gym}
\acrodef{PINN}{physics-informed neural network}
\acrodef{QoT}{quality of transmission}
\acrodef{RA}{resource assignment}

\begin{document}

\title{Merging Optical Networking Specialist and Data-Driven Knowledge via Neuro-Symbolic AI}

\author{Carlos Natalino~\orcidlink{0000-0001-7501-5547},\authormark{1, *} Omran Ayoub \orcidlink{0000-0002-3884-3594}\authormark{2}}

\address{\authormark{1}Department of Electrical Engineering, Chalmers University of Technology, 412 96 Gothenburg, Sweden\\
\authormark{2}University of Applied Sciences and Arts of Southern Switzerland, 6928 Lugano, Switzerland}
\email{\authormark{*}carlos.natalino@chalmers.se}

%% Do not add a copyright statement. Optica will add it.
\begin{abstract}
Data-driven models can learn shortcuts that mislead decisions.
We propose neuro-symbolic models merging monitoring data with specialist knowledge.
In QoT estimation, ours matches test accuracy, cuts resource-assignment query errors 2.7--6.9$\times$, and improves modulation format decisions.
\end{abstract}

\section{Introduction}

The telecom industry was an early adopter of symbolic \ac{AI}, whose expert systems encoded the knowledge of network specialists as rules \cite{Allwood_1990_DiagnosingFaultsTelecommunications}.
These rules require an exhaustive system model and precise parameter values.
In optical networks, modeling the entire system is challenging, and parameters drift from their \ac{BoL} records as equipment ages and is repaired.
To cope with parameter drift, analytical \ac{QoT} models such as the \ac{GN} model are operated with margins~\cite{Seve_2021_AssociatingMachinelearningAnalytical}.
Data-driven estimators instead learn the network from monitored lightpaths~\cite{Lu_2021_PerformanceComparisonsMachine}, but leave specialist knowledge aside.

Without specialist knowledge, a data-driven estimator can learn a \emph{shortcut}, a correlation that fits the training lightpaths without reflecting reality, such as reading the \ac{QoT} off the modulation format rather than off the impairments along the path~\cite{Geirhos_2020_ShortcutLearningDeep, Ayoub_2023_ExplainableArtificialIntelligence}.
Such a shortcut holds for lightpaths similar to the training ones but fails on the \ac{RA} algorithm queries that evaluate solutions never deployed.
On these queries, a fraction of a dB of \ac{QoT} error already leads the \ac{RA} to an infeasible format or wasted spectral efficiency~\cite{Lechowicz_2025_BetterQoTEstimation}.

Specialist knowledge can prevent such shortcuts.
Hybrid estimators inject it through the \ac{GN} model, either calibrated on monitored lightpaths~\cite{Seve_2021_AssociatingMachinelearningAnalytical} or added as a residual to the loss of \acp{PINN}, which also learn its unknown parameters~\cite{Raissi_2019_PhysicsinformedNeuralNetworks}.
Both need the closed-form model and per-span parameters, and capture only what the model parameterizes.
A physics-guided network instead enforces the power law of \ac{NLI} on unlabeled power-shifted inputs~\cite{Liu_2022_FusingPhysicsFiber}.
Neuro-symbolic \ac{AI} generalizes this approach by capturing knowledge as \emph{axioms}, logical statements about the estimates such as ``a lightpath is no better than its segments'', and considering the \emph{satisfaction} of this \emph{knowledge base}, a differentiable score from 0 (violated everywhere) to 1 (satisfied everywhere), in the loss function~\cite{Badreddine_2022_LogicTensorNetworks}.
Since axioms relate estimates to one another, they need neither labels nor parameter values
This suits optical networks, where specialists know much about how the system operates, even though modeling it as a whole is impractical.
Yet neuro-symbolic \ac{AI} has not been applied to \ac{QoT} estimation, and whether specialist knowledge prevents shortcuts on the \ac{RA} queries remains untested.

We therefore propose a neuro-symbolic \ac{QoT} estimator, trained to fit monitored lightpaths and to satisfy transmission axioms.
We encode specialist knowledge into five axioms on the \ac{QoT} and evaluate the estimator on the \ac{RA} queries and on the resulting format decisions.
To our knowledge, this paper is the first to use neuro-symbolic \ac{AI} to merge specialist knowledge with data-driven learning in an optical network.
On a simulated network whose span parameters drifted from their \ac{BoL} records, our estimator, trained with only three of these axioms, matches the test accuracy of an \ac{MLP} and of XGBoost, cuts their \ac{MAE} on the \ac{RA} queries by 2.7$\times$ and 6.9$\times$, and raises correct format decisions from 78.0\% (\ac{MLP}) to 89.1\%.
By capturing specialist knowledge through a few axioms instead of an exhaustive rule set, neuro-symbolic \ac{AI} represents a promising step toward data- and knowledge-driven trustworthy \ac{AI} for optical networks.

\section{Neuro-Symbolic QoT Estimation}

\begin{figure}[t]
    \centering
    \scalebox{0.99}{% Method overview (TikZ), v3 (v2 compacted vertically), drawn at natural size: \input by main_v2.tex WITHOUT
% \resizebox so that every label renders at \small (9 pt in the 10 pt document). Must fit \linewidth.
% Changes from v1: operators badged O1-O4, axioms badged C/M/P/L/F with the operator each one
% uses, and the split producing a first and a second segment (x_1, x_2) instead of prefix/suffix.
\begin{tikzpicture}[
    font=\small,
    >=Stealth,
    box/.style={draw, rounded corners=2pt, align=center, inner sep=2pt},
    hop/.style={draw, minimum width=5mm, minimum height=4mm, inner sep=0pt, fill=blue!8},
    op/.style={draw, rounded corners=2pt, fill=orange!12, align=left, inner sep=1.5pt,
        minimum width=23mm, minimum height=4.6mm, text width=21mm},
    obadge/.style={rounded corners=1.5pt, fill=orange!80!black, text=white,
        font=\small\bfseries, inner sep=1.2pt, minimum height=4.6mm},
    ax/.style={draw, rounded corners=2pt, fill=green!10, align=left, inner sep=2pt},
    arr/.style={->, semithick, gray!70!black},
    data/.style={draw, rounded corners=2pt, fill=violet!7},
]
\newcommand{\ab}[1]{\textcolor{green!40!black}{\textbf{#1}}}
\newcommand{\ob}[1]{\textcolor{orange!80!black}{\,#1}}
% Every column spans the same band, from the bottom of O4 (-0.65) to the top of g (1.95).
% ---------------------------------------------------------------- lightpath
\draw[data] (-0.15, -0.65) rectangle (2.2, 1.95);
\node (lp) at (1.05, 1.75) {lightpath $x$};
\foreach \i/\lab in {0/1, 1/2, 2/3, 3/4} {
    \node[hop] at (0.25 + 0.53*\i, 1.1) {$e_{\lab}$};
}
\node[align=center] at (1.05, 0.4) {link embedding\\$\oplus$ link state};
\node[box, fill=white, minimum height=4.6mm] at (1.05, -0.32) {$P$, $B$, $M$, $R_b$};
% ---------------------------------------------------------------- operators
\node[op] (o1) at (4.1, 1.32) {split: $x_1$, $x_2$};
\node[op] (o2) at (4.1, 0.74) {power: $x[P\pm\Delta]$};
\node[op] (o3) at (4.1, 0.16) {format: $x[M']$};
\node[op] (o4) at (4.1, -0.42) {channel: $x\oplus\mathrm{ch}$};
\foreach \o/\t in {o1/O1, o2/O2, o3/O3, o4/O4} {
    \node[obadge, anchor=east] (b\o) at (\o.west) {\t};
    \draw[arr] (2.2, 0.4) -- (b\o.west);
}
% ---------------------------------------------------------------- estimator
\node[box, fill=gray!10, minimum height=26mm, minimum width=11mm] (g) at (6.2, 0.65)
    {estimator\\$g_\theta$};
\foreach \o in {o1, o2, o3, o4} { \draw[arr] (\o.east) -- (g.west |- \o); }
\draw[arr] (2.2, 1.75) -- (g.west |- lp);
% ---------------------------------------------------------------- axioms
\node[ax, minimum height=26mm, anchor=west] (kb) at (7.05, 0.65) {%
    \textbf{knowledge base $\mathcal{K}$}\\
    \ab{C}\; $0 \le g(x_1) \boxplus g(x_2) - g(x) \le \delta_C$\ob{O1}\\
    \ab{M}\; $g(x) \le \min\{g(x_1), g(x_2)\}$\ob{O1}\\
    \ab{P}\; $-2\Delta \le g(x[P{+}\Delta]) - g(x) \le \Delta$, concave\ob{O2}\\
    \ab{L}\; $g(x\oplus\mathrm{ch}) \le g(x)$\ob{O4}\\
    \ab{F}\; $\lvert g(x[M']) - g(x)\rvert \le \delta_F$\ob{O3}};
\draw[arr] (g.east |- kb.west) -- (kb.west);
% ---------------------------------------------------------------- objective
\node[box, data, inner ysep=2pt, anchor=north] (y) at (14.4, 1.95) {Label $y$};
\node[box, fill=green!4, inner ysep=2pt, anchor=south] (sat) at (14.4, -0.65)
    {Real Logic\\$\to \mathrm{SatAgg}(\mathcal{K})$};
\draw[arr] (kb.east |- sat) -- (sat.west);
\path (y.south) -- (sat.north) node[midway, box, fill=red!6, inner ysep=2pt] (loss)
    {$\mathcal{L} = \mathcal{L}_{\mathrm{sup}}$\\$+\,\lambda\bigl(1-\mathrm{SatAgg}\bigr)$};
\draw[arr] (y) -- (loss);
\draw[arr] (sat) -- (loss);
\end{tikzpicture}}
    \caption{Proposed neuro-symbolic QoT estimation where axioms score the estimates of a lightpath and its derived hypothetical lightpaths (O1--O4).}
    \label{fig_method}
\end{figure}
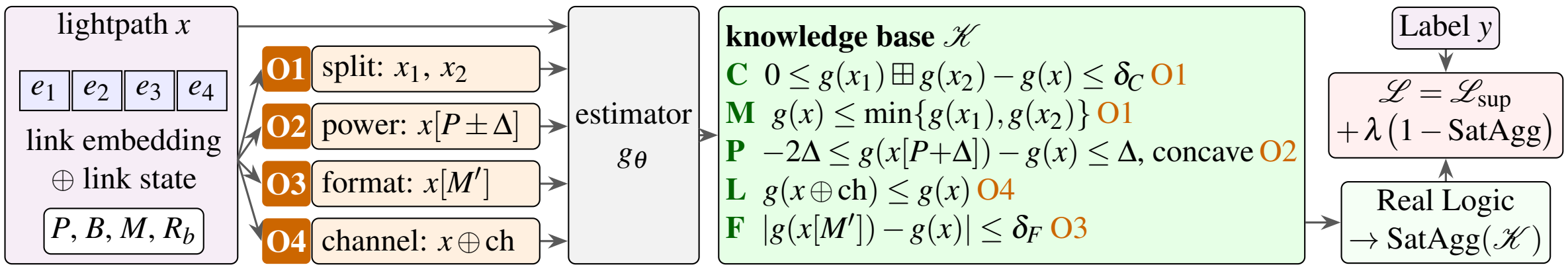

Our estimator $g_\theta$ regresses a numerical \ac{QoT} value from a lightpath $x$, following the link-level representation of~\cite{Lechowicz_2025_BetterQoTEstimation}.
The lightpath features are the launch power $P$, bandwidth $B$, central frequency, data rate $R_b$ and format $M$, each link of the route adds a learned embedding of its identity and its state (length, spans, occupancy, channels, neighbors), and path totals complete the input $x$.
It is usually fitted to monitored labels by the mean squared error $\mathcal{L}_{\mathrm{sup}}$.
To test estimates without labels, four operators derive \emph{hypothetical lightpaths} from each training lightpath (Fig.~\ref{fig_method}):
\emph{O1} splits the route at a random node into a first and a second segment, $x_1$ and $x_2$,
\emph{O2} shifts the launch power by $\pm\Delta$,
\emph{O3} swaps the format for $M'$ at equal bandwidth, and
\emph{O4} adds a channel on one link.
They carry no label and serve only in training, where the axioms compare their estimates with that of the original lightpath.

The five axioms in our knowledge base (Fig.~\ref{fig_method}) follow the intuition from the closed-form \ac{GN} model and are applicable for any span parameters~\cite{RanjbarZefreh_2020_AccurateClosedFormRealTime}.
Segments in series add their noise-to-signal ratios, so two segments of \ac{QoT} $a$ and $b$ (dB) combine into $a\boxplus b=-10\log_{10}(10^{-a/10}+10^{-b/10})$.
\emph{Composition (C)}: noise adds up link by link, $g(x_1)\boxplus g(x_2)\approx g(x)$, up to a small gap $\delta_C$, as the second segment, launched afresh, sees slightly less self-channel \ac{NLI}.
\emph{Path monotonicity (M)}: a lightpath is no better than its segments, which C's lower bound implies.
\emph{Power law (P)}: the \ac{ASE}, self- and cross-channel \ac{NLI} contributions scale as $P^{-1}$, $P^{2}$ and $P^{0}$, so a step of $\Delta>0$\,dB moves the \ac{QoT} by $-2\Delta$ to $\Delta$\,dB, in a concave fashion.
\emph{Load monotonicity (L)}: an extra channel cannot improve the \ac{QoT}.
\emph{Format bound (F)}: changing the format moves the \ac{QoT} by at most $\delta_F$.

Real Logic~\cite{Badreddine_2022_LogicTensorNetworks} turns each inequality into a truth, 1 when it holds and $\exp(-d/\tau)$ when violated by $d$\,dB, so only violations drive training.
An axiom takes the truth of its least true inequality, aggregated over a batch by a generalized mean of order $p$ that stresses the worst violations.
Aggregating the axioms likewise gives the satisfaction $\mathrm{SatAgg}(\mathcal{K})$, and the loss adds $\lambda(1-\mathrm{SatAgg}(\mathcal{K}))$ to $\mathcal{L}_{\mathrm{sup}}$ (Fig.~\ref{fig_method}).
Since a satisfied axiom contributes no gradient, we keep only the violated axioms, a check that needs no labels.

\vspace{-1mm}
\section{Setup}
\vspace{-1mm}

We collect the dataset with the Optical Networking Gym~\cite{Natalino_2024_OpticalNetworkingGym}, simulating dynamic \ac{RA} on Nobel-EU (28 nodes, 41 links, 320 slots of 12.5\,GHz, spans $\le$80\,km) with BPSK to 64QAM, 10 to 400\,Gb/s and launch powers from $-4$ to 2\,dBm.
Each span draws its fiber loss, noise figure and connector loss from $[0.18,0.24]$\,dB/km, $[4.5,6.5]$\,dB and $[0,1.5]$\,dB, against \ac{BoL} records of 0.21\,dB/km, 5.5\,dB and no loss.
Our \ac{QoT} metric is the \ac{GSNR}, labeled by the incoherent closed-form \ac{GN} model with the CFM2 format correction~\cite{RanjbarZefreh_2020_AccurateClosedFormRealTime} at the current span parameters, whereas the \ac{GN} baseline uses the \ac{BoL} records.
The \ac{RA} policy, KSP-FF-BM, tries $k=5$ shortest paths, first-fit spectrum and the most efficient format that the true \ac{GSNR} allows.
Of 60\,000 requests at 300\,Erlang, 55\,834 become lightpaths, split 70/15/15 for training, validation and testing.
For 3\% of the requests, every path--format pair the \ac{RA} evaluates is logged, giving 46\,245 \ac{RA} queries.

All neural estimators share a 6-dimensional link embedding and two SiLU layers of 128 units, trained with Adam.
We use $\tau=0.25$\,dB, $p=2$, $\Delta\in[0.5,2]$\,dB, $\delta_C=0.4$\,dB and $\delta_F=0.6$\,dB, the latter two rounding up the largest gaps that the \ac{GN} baseline gives on training lightpaths (0.32 and 0.55\,dB), so they need no measurement.
The \ac{MLP} drops the knowledge term (its format-blind variant also the format and data rate), the \ac{PINN} replaces it by the residual to the \ac{GN} baseline on the same hypothetical lightpaths~\cite{Raissi_2019_PhysicsinformedNeuralNetworks}, and XGBoost adds a binary path vector.
The \ac{GN} baseline also runs with design margins $\mu$ matching our aggressive or conservative decision rate.
We select each $\lambda\in\{0.01,0.03,\dots,3\}$ as the largest within one standard error of the best validation error, and the knowledge base keeps the axioms that the \ac{MLP} violates on over 1\% of validation lightpaths, i.e., C, P and F (CPF).
Our training, 7$\times$ slower than the \ac{MLP}'s, still improves at the 300-epoch budget, so our errors are conservative.

We report the \ac{GSNR} \ac{MAE} on test lightpaths, which hold only the path--format pairs the \ac{RA} chose, and on the \ac{RA} queries, which hold every pair it evaluated.
There, the \ac{RA} selects, per request and path, the most efficient format estimated to clear its threshold (3.7--19.0\,dB), a correct, aggressive (infeasible) or conservative decision.

\section{Results}

Table~\ref{tab_main} reports the \ac{GSNR} \ac{MAE} on test lightpaths, queries, lightpaths of another \ac{RA} policy, and hypothetical lightpaths derived from the test ones (labeled for evaluation).
All learned estimators nearly halve the test \ac{MAE} of the \ac{GN} baseline, which errs only through the drift.
Yet, on the queries, the \ac{MLP} and XGBoost fall behind the \ac{GN} baseline (1.04 and 2.62 vs.\ 0.47\,dB), as their estimates spread across formats by 3.11 and 7.77\,dB on average, against 0.05\,dB in truth.
\emph{Test lightpaths thus hide the shortcut}. Like the training lightpaths, they hold only the formats the \ac{RA} chose, whereas the queries also hold those it rejected.
The \ac{PINN}, anchored to the \ac{BoL} records, sits in between (0.72\,dB) and errs almost as much as the \ac{GN} baseline on hypothetical lightpaths (0.43 vs.\ 0.47\,dB).
Ours is the most accurate on all four sets, so \emph{knowledge costs no test accuracy, yet removes most of the query error}.
Its spread (0.38\,dB) remains, as F only bounds the effect of the format.
Dropping the format (format-blind \ac{MLP}) also avoids the shortcut (0.39\,dB on queries) but costs test accuracy (0.25\,dB) and correct decisions (85.6\%).
Ours makes the most (89.1\%), with the fewest aggressive ones among learned estimators.
No margin ($\mu$) improves the \ac{GN} baseline above 83.6\% correct decisions, as a uniform margin cannot mitigate a per-span drift.

\begin{table}[t]
    \centering
    \renewcommand{\arraystretch}{0.88}
    \caption{5-seed means (std $\leq$0.002/0.03\,dB on test/queries; XGBoost 0.18\,dB). Hypoth.: from test lightpaths (favor ours, \ac{PINN}). Spread: over formats (truth 0.05\,dB).}
    \label{tab_main}
    \scalebox{0.8}{% Generated by `python -m ongqot.cli report`; do not edit by hand.
\begin{tabular}{lcccccccc}
\toprule
 & \multicolumn{4}{c}{GSNR MAE (dB)} & format & \multicolumn{3}{c}{format decisions (\%)} \\
\cmidrule(lr){2-5}\cmidrule(lr){7-9}
Estimator & test & queries & policy & hypoth. & spread (dB) & correct & aggr. & cons. \\
\midrule
GN model, BoL records & 0.45 & 0.47 & 0.41 & 0.47 & \textbf{0.06} & 82.9 & \textbf{7.9} & 9.1 \\
\quad $\mu=-0.04$\,dB & -- & -- & -- & -- & -- & 83.2 & 8.5 & 8.3 \\
\quad $\mu=-0.42$\,dB & -- & -- & -- & -- & -- & 81.9 & 15.7 & 2.4 \\
XGBoost & 0.23 & 2.62 & 0.40 & 1.82 & 7.77 & 62.8 & 37.1 & \textbf{0.1} \\
MLP & 0.23 & 1.04 & 0.37 & 0.76 & 3.11 & 78.0 & 20.5 & 1.5 \\
MLP, format-blind & 0.25 & 0.39 & 0.38 & 0.40 & 0.00 & 85.6 & 11.8 & 2.7 \\
PINN & 0.23 & 0.72 & 0.37 & 0.43 & 1.18 & 81.0 & 17.3 & 1.7 \\
Neuro-symbolic & \textbf{0.22} & \textbf{0.38} & \textbf{0.30} & \textbf{0.31} & 0.38 & \textbf{89.1} & 8.6 & 2.3 \\
\bottomrule
\end{tabular}
}
\end{table}

\begin{figure}[t]\centering\includegraphics[width=0.99\linewidth]{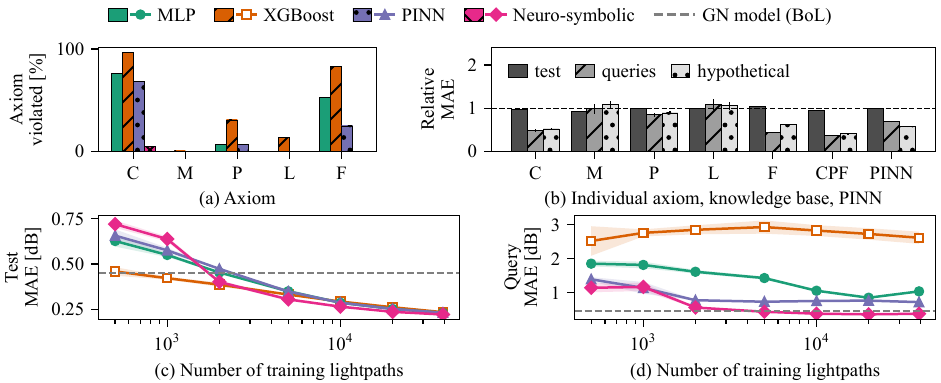}%
    \caption{\footnotesize{(a) Test lightpaths violating each axiom. (b) Each individual axiom ($\lambda$ of F, L at grid edges), knowledge base CPF and \ac{PINN} vs.\ the \ac{MLP}. (c, d) \ac{MAE} vs.\ training lightpaths, $\pm$1 std, 3 seeds.}}
    \label{fig_results}
\end{figure}

Fig.~\ref{fig_results}(a) shows the share of test lightpaths on which each estimator violates each axiom, and Fig.~\ref{fig_results}(b) shows the \ac{MAE} of our estimator trained with each axiom alone or with the knowledge base CPF, and of the \ac{PINN}, relative to the \ac{MLP}.
The learned baselines mainly violate C and F, with the \ac{MLP} violating them on about three-quarters and half of the test lightpaths, respectively, whereas ours almost never violates any axiom.
As the \ac{RA} set 64QAM only on high-\ac{GSNR} lightpaths, the format alone predicts the \ac{GSNR} in training~\cite{Ayoub_2023_ExplainableArtificialIntelligence}, and the \ac{MLP} overestimates the query \ac{GSNR} by 0.82\,dB on average (ours 0.24\,dB). F forbids this directly, and C indirectly, as a format-based estimate would put the combination of two segments 3\,dB below the whole.
Violations, not validation error, thus identify the useful axioms, without labels. The gains persist for $\tau$ of 0.1--1\,dB, $p$ of 1--4 and a squared hinge, so they come from knowledge, not logic. Knowledge must match the field, though: with 22\,dB transceiver noise, composition double-counts the transceiver and our test \ac{MAE} exceeds the \ac{MLP}'s by 23\%, until subtracting the datasheet transceiver noise once restores our lead. Finally, Fig.~\ref{fig_results}(c, d) shows the \ac{MAE} versus training set size. At 500 lightpaths, XGBoost has the lowest test but the highest query \ac{MAE}, and ours the lowest query \ac{MAE}. With more data, all test \acp{MAE} fall, but the query \acp{MAE} of the \ac{MLP} and XGBoost level off above the \ac{GN} baseline, as the \ac{RA} keeps tying the format to the \ac{GSNR}. Reselecting $\lambda$ per size cuts our query \ac{MAE} by 31--41\% at 500--1\,000 lightpaths, so knowledge matters most with scarce data.

\section{Conclusion}

A few transmission axioms, free of physical parameters, let a \ac{QoT} estimator learn from data and specialist knowledge, avoiding shortcuts that plain test accuracy misses.
As specialists can state axioms for other tasks, neuro-symbolic \ac{AI} could bring their knowledge into data-driven tools operating optical networks.

\vspace{3mm}
\noindent{\textbf{Acknowledgements:} This work has been supported by the EUREKA CELTIC-NEXT \href{https://sustainet.de/sustainet-advance/}{SUSTAINET-Advance} project, funded by the Swiss Innovation Agency Innosuisse No. \href{https://www.aramis.admin.ch/Grunddaten/?ProjectID=60058&Sprache=en-US}{119.588 INT-ICT}, and by Vinnova (Sweden's Innovation Agency) No. \href{https://www.vinnova.se/en/p/sustainable-technologies-for-advanced-resilient-and-energy-efficient-networks---advance}{2025-02987}.\par}

\bibliographystyle{opticaconf}
\bibliography{references}

\end{document}